\documentclass{article}

 \usepackage[dblblindworkshop, final]{neurips_2026}

\usepackage[utf8]{inputenc} 
\usepackage[T1]{fontenc}    
\usepackage{hyperref}       
\usepackage{url}            
\usepackage{booktabs}       
\usepackage{amsfonts}       
\usepackage{nicefrac}       
\usepackage{microtype}      
\usepackage{xcolor}         
\usepackage{multirow}
\usepackage{amsmath}

\usepackage{graphicx}
\usepackage{float}
\usepackage{algorithm}
\usepackage{algpseudocode}
\usepackage{sidecap}
\usepackage{adjustbox}

\usepackage[T1]{fontenc}
\usepackage[utf8]{inputenc}
\usepackage{booktabs}
\usepackage{array}
\usepackage{xcolor}
\usepackage{tikz}
\usepackage{pgfplots}
\pgfplotsset{compat=1.18}
\usepackage{hyperref}

\definecolor{series1}{HTML}{2A78D6}   
\definecolor{series2}{HTML}{EB6834}   
\definecolor{series3}{HTML}{1BAF7A}   
\definecolor{inksoft}{HTML}{52514E}
\definecolor{rule}{rgb}{0,0,0}
\title{SWO: Structured Workflow Optimization \\ for Self-Improving AI Agents}
\workshoptitle{First Workshop on Meta Agents: Managing Agents that Manage Agents}

\author{%
  Yun-Yun Tsai \\
  Columbia University\\
  \small\texttt{yt2781@columbia.edu}\\
  \And
  Renjie LI \\
  Cresta AI \\
  \small\texttt{renjie.li@cresta.ai} \\
  \And
  Ming Yin \\
  Cresta AI \\
  \small\texttt{ming.yin@cresta.ai} \\
  \And
  Xuyang Zhao \\
  Cresta AI \\
  \small\texttt{jason.zhao@cresta.ai} \\
  \And
  Duo Ding \\
  Cresta AI \\
 \small\texttt{duo.ding@cresta.ai} \\
    \And
  Junfeng Yang \\
  Columbia University \\
 \small \texttt{junfeng.yang@columbia.edu} \\
}

\begin{document}

\maketitle

\begin{abstract}

Reliable deployment of AI agents still requires substantial human effort to inspect failures, identify root causes, modify the appropriate workflow component, and repeatedly re-evaluate the system. This challenge becomes more severe as agent workflows grow more complex and failures can arise from prompts, tools, routing logic, workflow structure, or code.
We introduce \emph{Structured Workflow Optimization (SWO)}, an evaluation-driven framework for iterative agent self-improvement. SWO provides the meta-optimizer with three forms of structured context: (1) structured failure evidence, (2) an explicit editable-surface representation over prompts, tools, workflow scaffolding, and executable code, and (3) cross-iteration optimization memory that records previous interventions and outcomes. This structure helps the optimizer diagnose failures, select appropriate intervention surfaces, and avoid redundant or regressive updates.
Across the $\tau$-bench benchmark family and VitaBench, SWO consistently
improves task success and outperforms unconstrained native-agent
self-optimization. SWO achieves up to a $21.0$-point Pass$^1$ improvement on the $\tau$-bench
benchmark family and a $6.7$-point improvement on VitaBench, while reducing optimization-token usage by approximately $17.4\%$
and $27.3\%$, respectively. These results suggest that reliable agent
self-improvement depends not only on stronger optimization models, but also on
structuring the evidence, intervention space, and optimization history
available to the optimizer.

\end{abstract}

\section{Introduction}

Large Language Models (LLMs) are widely adopted in agentic systems, where they are embedded into agent workflows to solve multi-step tasks such as coding~\cite{xia2024agentlessdemystifyingllmbasedsoftware}, debugging~\cite{liu2025largelanguagemodelbasedagents}, customer support~\cite{yao2024tau}, and information retrieval~\cite{xi2025surveyllmbaseddeepsearch}. These systems typically combine LLMs with external tools (e.g., web search, code execution, and database access), along with role-specific LLM modules (e.g., planners, executors, and retrievers) that decompose complex tasks, select actions, and generate intermediate responses within the workflow~\cite{wu2023autogenenablingnextgenllm}.

Building such agentic systems is more challenging than constructing a single model because they often consist of multiple interacting sub-agents, task-decomposition logic, and routing policies that determine which modules to invoke~\cite{guo2024largelanguagemodelbased, 10.1145/3706598.3713581}. The behavior and performance of the overall system depend on how these components reason, execute, and interact over long execution trajectories, making both system design and debugging highly non-trivial.

The standard development loop is intuitive but labor-intensive. A developer typically runs an evaluation suite, inspects failed trajectories, identifies the root cause, modifies the agent, and evaluates the revised version. As agent workflows become more complex, the speed of this iterative evaluation-and-repair process becomes a major bottleneck in agent development.
This raises our research question: \emph{Can an agent improve its own workflow?}

\begin{figure*}[t]
    \centering
    \includegraphics[width=0.999\textwidth]{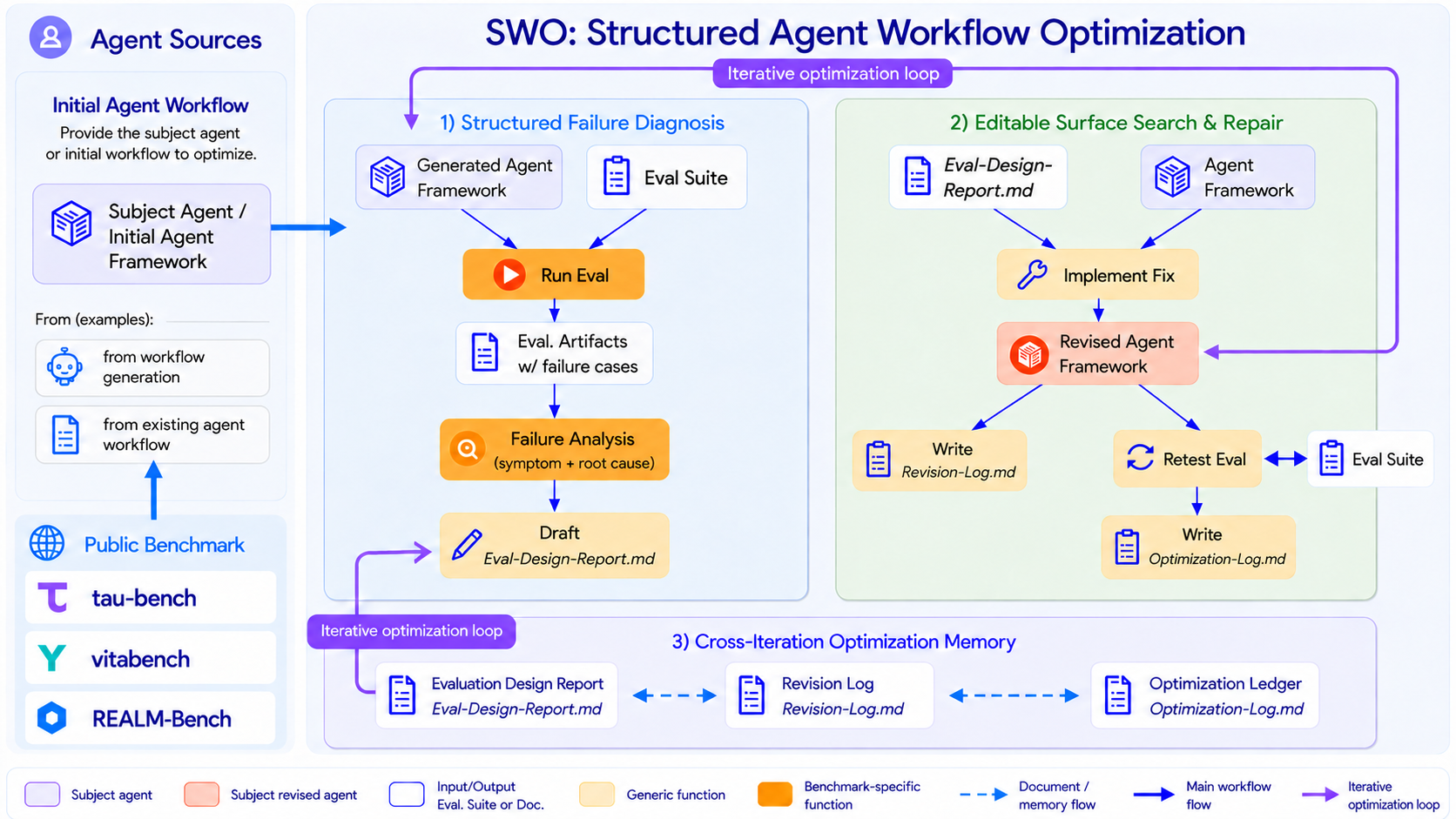}
    \caption{
    Overview of Structured Workflow Optimization (SWO).
    SWO takes an initial agent workflow and evaluation suite as input and improves the agent through three iterative components:
    \textbf{structured failure diagnosis},
    \textbf{editable-surface search and repair}, and
    \textbf{cross-iteration optimization memory}.
    Failure evidence is used to diagnose root causes and guide localized workflow edits, while evaluation reports, revision logs, and optimization history are retained across iterations to support subsequent repairs.
    }
    \label{fig:agent-flow-optimization}
\end{figure*}

A straightforward approach is to place a meta-agent directly in the development loop. Given the current agent workflow and evaluation suite, the meta-agent can inspect failures, propose modifications, apply them, and rerun the evaluation. However, we observe that such native-agent optimization remains unreliable due to three main challenges.

First, \textbf{incorrect failure attribution}: a native agent-based optimizer may generate failure analyses based on raw trajectories and its own interpretation of the agent codebase, which can lead to incomplete or inconsistent coverage of failure categories.

Second, \textbf{a large and heterogeneous editable surface}: unlike prompt optimization, where the search space is typically constrained and predefined, workflow optimization may involve control flow in the agent scaffold, sub-agent prompts, routing logic, tool calls and schemas, and custom executable code. An unconstrained optimizer may focus primarily on prompt-level modifications and fail to explore more appropriate intervention surfaces.

Third, \textbf{lack of consistent cross-iteration tracking}: a native-agent optimizer may not maintain a structured record of previous modifications and their outcomes. As a result, it may revisit the same failure and repeatedly propose similar fixes across iterations. Optimization therefore behaves as a sequence of independent edits rather than as a cumulative, history-aware repair process.

In our work, we introduce Structured Workflow Optimization (SWO), an
evaluation-driven framework for automatically improving complex LLM-agent
workflows. Rather than asking a meta-agent to optimize directly from an
aggregate score and raw trajectories, SWO structures the optimization
problem along three complementary dimensions: failure evidence, intervention
space, and optimization history. As illustrated in
Figure~\ref{fig:agent-flow-optimization}, these dimensions are instantiated through three
components: \textbf{structured failure diagnosis},
\textbf{editable-surface search and repair}, and
\textbf{cross-iteration optimization memory}.
\section{Related Work}

\subsection{Agent Optimization and Repair}

Existing work has increasingly explored automated optimization of LLM-based
systems. DSPy~\cite{khattab2024dspy} treats an LLM application as a program
composed of modular LM calls and automatically tunes the instructions used by
those modules. MIPRO~\cite{opsahlong2024optimizinginstructionsdemonstrationsmultistage}
jointly searches over instructions and few-shot demonstrations, while
OPRO~\cite{yang2024largelanguagemodelsoptimizers} formulates optimization as
a natural-language task in which an LLM proposes improved candidates based on
previously evaluated solutions and their scores. GEPA~\cite{agrawal2026gepareflectivepromptevolution}
further incorporates execution trajectories and reflective feedback to evolve
candidate prompts or programs.

More recent methods broaden the search space to workflow structure itself.
AFlow~\cite{zhang2025aflowautomatingagenticworkflow} searches over
code-represented agent workflows using execution feedback, while
$A^2$Flow~\cite{zhao2025a2flowautomatingagenticworkflow} introduces reusable
abstraction operators and operator-level memory to facilitate workflow search.
These methods substantially expand the scope of automated agent optimization,
but generally assume that the optimizable variables, operators, or candidate
structures are specified in advance.

A complementary line of work focuses on agent debugging and repair.
HarnessFix~\cite{chen2026failedtrajectoriesreliablellm},
DoVer~\cite{ma2026doverinterventiondrivenautodebugging},
FAMA~\cite{saeidi2026famafailureawaremetaagenticframework}, and
AgentDebug~\cite{agentdebug2025} study how execution failures can be localized,
diagnosed, and translated into targeted corrections rather than relying only
on aggregate task scores. SWO is related to both optimization and debugging,
but focuses on structuring the information available to the meta-optimizer
throughout the repair process. Specifically, SWO organizes optimization around
three forms of context: \textbf{structured failure evidence}, an explicit
\textbf{editable intervention space}, and \textbf{cross-iteration optimization
history}. This allows the optimizer to reason jointly about \emph{what failed},
\emph{where the workflow should be modified}, and \emph{which interventions
have already been attempted and validated}, rather than treating diagnosis,
editing, and iterative repair as separate decisions.

\subsection{Benchmarks for Agent Evaluation}

Existing agent benchmarks increasingly evaluate language models in interactive
environments rather than through static question answering. Early benchmark
suites such as AgentBench~\cite{liu2023agentbench} evaluate multi-turn
reasoning, decision making, and instruction following across heterogeneous
interactive environments, while GAIA~\cite{mialon2023gaiabenchmarkgeneralai}
focuses on general-purpose assistants that combine reasoning, tool use,
multimodal understanding, and external information access.

More recent benchmarks provide increasingly realistic environments for
evaluating tool-using and workflow-based agents. $\tau$-bench~\cite{yao2024tau}
evaluates conversational agents that must interact with simulated users,
follow domain-specific policies, and invoke external tools to modify backend
states. In addition to task success, $\tau$-bench emphasizes execution
reliability by repeatedly evaluating the same task under stochastic interaction
trajectories. Its setting is particularly suitable for evaluating optimization
of prompts, tool-use policies, tool interfaces, and recovery behavior within a
single-agent workflow. Extensions of $\tau$-bench, including
$\tau^2$-bench~\cite{barres2025tau2}, $\tau$-Knowledge~\cite{shi2026tau},
and $\tau$-Voice~\cite{ray2026tauvoicebenchmarkingfullduplexvoice}, broaden the benchmark family to additional interaction
settings and modalities.

VitaBench~\cite{he2025vitabench} extends this setting to more heterogeneous
and long-horizon real-world service scenarios. It evaluates agents across
multiple domains and large tool spaces, including both single-scenario and
cross-scenario tasks. The latter require agents to maintain user intent,
select and sequence heterogeneous tools, reason across domain boundaries, and
satisfy temporal or spatial constraints. Consequently, VitaBench provides a
useful testbed for evaluating whether workflow optimization improves
long-horizon planning, tool routing, and cross-domain orchestration.

Complementarily, REALM-Bench~\cite{geng2025realmbenchbenchmarkevaluatingmultiagent}
focuses on multi-agent planning, scheduling, and coordination under realistic
constraints. It evaluates both individual models and multi-agent frameworks on
tasks involving resource allocation, dependency management, coordination, and
dynamic replanning. REALM-Bench therefore provides a natural evaluation
setting for studying structural optimization of multi-agent workflows,
including agent decomposition, communication, routing, and coordination
strategies.
\section{Method}
\label{sec:method}

We study the problem of automatically improving an existing LLM-agent workflow
using an external evaluation suite. Unlike prompt optimization, where the
optimization variable is typically a single instruction or a set of
demonstrations, an agent workflow contains multiple heterogeneous components
whose interactions determine end-to-end behavior. Our goal is therefore to
optimize the \emph{entire agent workflow} while identifying both the source of
each failure and the appropriate component to modify.

\subsection{Problem Formulation}
\label{sec:problem_formulation}

Let an agent workflow be denoted by
$\mathcal{A}=\left(\mathcal{S},\mathcal{P},\mathcal{T},\mathcal{C}\right)$,
where $\mathcal{S}$ denotes the workflow scaffolding and control flow,
$\mathcal{P}$ denotes natural-language prompts,
$\mathcal{T}$ denotes tool interfaces and declarations,
and $\mathcal{C}$ denotes executable custom code.

Given an evaluation suite $\mathcal{D} = \{x_i\}_{i=1}^{N}$,
executing agent $\mathcal{A}$ on the suite at optimization iteration $t$
produces trajectories
$\tau_i^{(t)} = \mathcal{A}^{(t)}(x_i)$.
An external evaluator $E$ then evaluates each trajectory:
$e_i^{(t)} = E(\tau_i^{(t)})$,
where $e_i^{(t)}$ denotes the corresponding evaluation outcome.

A conventional optimizer may reduce these outcomes to a scalar objective
\begin{equation}
R(\mathcal{A})
=
\frac{1}{N}
\sum_{i=1}^{N} r_i,
\end{equation}
where $r_i$ indicates whether test case $i$ succeeds.
However, a scalar reward only indicates whether an agent succeeds or fails and
provides limited information about why it fails or where the workflow should
be modified.

We therefore represent the optimization context at iteration $t$ in a
structured form:
\begin{equation}
    \mathcal{Z}^{(t)}
    =
    \left(
    \mathcal{F}^{(t)},
    \mathcal{U},
    \mathcal{H}^{(t)}
    \right),
    \label{eq:optimization_context}
\end{equation}
where $\mathcal{F}^{(t)}$ denotes structured failure evidence,
$\mathcal{U}$ describes the editable workflow surfaces for agent
$\mathcal{A}$,
and $\mathcal{H}^{(t)}$ contains the optimization history accumulated over
previous iterations.

A meta-agent $M$ then proposes an intervention
\begin{equation}
    \delta^{(t)}
    =
    M_{\mathrm{repair}}
    \left(
    \mathcal{A}^{(t)},
    \mathcal{Z}^{(t)}
    \right),
    \label{eq:meta_agent}
\end{equation}
which produces the next workflow
\begin{equation}
    \mathcal{A}^{(t+1)}
    =
    M_{\mathrm{apply}}
    \left(
    \mathcal{A}^{(t)},
    \delta^{(t)}
    \right).
    \label{eq:workflow_update}
\end{equation}

The revised workflow is subsequently evaluated before the intervention and its
outcome are incorporated into the optimization history.

\subsection{Structured Failure Diagnosis}
\label{sec:failure_diagnosis}

Our first component helps the optimizer capture failures and diagnoses more
systematically. We observe that a native agent optimizer may generate
arbitrary failure analyses during optimization, leading to unstable or
incomplete diagnoses. In addition, evaluators differ in their native failure
labels, but these failures can generally be projected onto three shared
dimensions:
\begin{equation}
    c_i \in
    \{\textsc{Action},\;\textsc{State},\;\textsc{Trajectory}\}.
\end{equation}

\emph{Action} captures failures in tool or API use, including missing calls,
incorrect tool selection, and invalid arguments.
\emph{State} captures incorrect task or environment outcomes, such as
incorrect database updates, unsatisfied environment assertions, or incorrect
persisted values.
\emph{Trajectory} captures failures in how the interaction unfolds, including
missing communication, incorrect routing or step ordering, policy violations,
and premature termination.

Each benchmark adapter retains its native categories, while $c_i$ provides a
cross-benchmark mapping of the observed failure type.
Table~\ref{tab:failure-taxonomy-mapping} shows the mapping between
benchmark-specific native categories and the unified SWO taxonomy.
For example, in $\tau$-bench and $\tau^2$-bench, database mismatches
(\texttt{DB}) and failed environment assertions
(\texttt{ENV\_ASSERTION}) map to \textsc{State};
missed expected calls (\texttt{ACTION\_MISSED}) map to \textsc{Action};
and missed required communication (\texttt{COMM\_MISSED}) maps to
\textsc{Trajectory}. Natural-language judge failures
(\texttt{NL\_FAIL}) are mapped according to the assertion being evaluated.

We construct a cluster identifier using the native category and evaluator
explanation. Within each native evaluator category, we normalize evaluator
explanations into canonical identifiers using benchmark-specific rules.
Failures with the same normalized identifier are grouped into the same failure
cluster; we do not rely on the meta-agent to infer the clustering structure
directly from raw trajectories.

We aggregate failures sharing the same identifier into a set of failure
clusters:
\begin{equation}
    \mathcal{F}^{(t)}
    =
    \{
    F_1^{(t)},
    \ldots,
    F_k^{(t)}
    \},
\end{equation}
where $k$ is the number of clusters.

The failure representation $\mathcal{F}^{(t)}$ follows the evaluator's
original failure taxonomy rather than requiring the meta-agent to infer an
unconstrained taxonomy directly from raw trajectories.
For each cluster $F_k^{(t)}$, the meta-agent predicts a root-cause hypothesis:
\begin{equation}
    h_k^{(t)}
    =
    M_{\mathrm{diag}}
    \left(
    F_k^{(t)},
    \mathcal{A}^{(t)}
    \right).
    \label{eq:diagnosis}
\end{equation}

The resulting diagnosis contains the observed failure symptom, supporting
evidence, a hypothesized root cause, and a candidate intervention.

\begin{table}[t]
\centering
\scriptsize
\setlength{\tabcolsep}{4pt}
\renewcommand{\arraystretch}{1.08}
\caption{
Mapping of benchmark-specific failure categories to the unified SWO taxonomy.
}
\label{tab:failure-taxonomy-mapping}
\begin{tabular}{lll}
\toprule
\textbf{Source} & \textbf{Native Category} & \textbf{SWO Taxonomy} \\
\midrule

\multirow{5}{*}{$\tau^2$-bench~\cite{barres2025tau2}}
& \texttt{ACTION\_MISSED} & \textsc{Action} \\
& \texttt{DB} & \textsc{State} \\
& \texttt{ENV\_ASSERTION} & \textsc{State} \\
& \texttt{COMM\_MISSED} & \textsc{Trajectory} \\
& \texttt{NL\_FAIL} & \textsc{Trajectory} \\

\midrule

\multirow{7}{*}{VitaBench~\cite{he2025vitabench}}
& \texttt{REFUSE\_INELIGIBLE} & \textsc{Trajectory} \\
& \texttt{INTENT\_CONDITIONAL} & \textsc{Trajectory} \\
& \texttt{ORDER\_[PLACED,DETAIL\_QTY,DETAIL\_TIME...]} & \textsc{State} \\
& \texttt{SEARCH\_QUERY} & \textsc{Action} \\
& \texttt{COMMUNICATE} & \textsc{Trajectory} \\
& \texttt{CONV\_END} & \textsc{Trajectory} \\
& \texttt{RUBRIC\_OTHER} & \textsc{Trajectory} \\
\bottomrule
\end{tabular}
\end{table}

\subsection{Editable Surface Search and Repair}
\label{sec:editable_surface}

After diagnosing a failure, the optimizer must determine \emph{where} to
intervene. Unlike a single-agent framework, a multi-agent workflow exposes a
substantially larger optimization space than a prompt-only system.
We therefore explicitly partition the editable workflow into four surfaces:
\begin{equation}
    \mathcal{U}
    =
    \{
    U_{\mathrm{scaffold}},
    U_{\mathrm{prompt}},
    U_{\mathrm{tool}},
    U_{\mathrm{code}}
    \}.
    \label{eq:editable_surfaces}
\end{equation}

\paragraph{Scaffold. $U_{\mathrm{scaffold}}$}
The scaffold captures the structural organization and control flow of the
agent, including sub-agent decomposition, routing behavior, escalation paths,
transfer targets, and tool declarations.
Changes at this level can affect a large portion of the workflow.

\paragraph{Prompt. $U_{\mathrm{prompt}}$}
The prompt surface contains natural-language instructions governing individual
agent components, including step ordering, clarification behavior, retry
logic, edge-case handling, and guardrail conditions.

\paragraph{Tool interface. $U_{\mathrm{tool}}$}
The tool surface captures how external or internal tools are exposed to the
agent, including tool names, argument schemas, available actions, and
interface definitions.

\paragraph{Custom code. $U_{\mathrm{code}}$}
The code surface corresponds to deterministic executable logic underlying
tools, including argument handling, return values, state updates, and error
paths.

Given a diagnosed failure cluster $F_k^{(t)}$, SWO predicts an editable
surface:
\begin{equation}
    u_k^{(t)}
    =
    M_{\mathrm{select\text{-}surface}}
    \left(
    h_k^{(t)},
    \mathcal{A}^{(t)},
    \mathcal{U}
    \right).
    \label{eq:surface_selection}
\end{equation}

Conditioned on the selected surface, the meta-agent generates a localized
modification:
\begin{equation}
    \delta_k^{(t)}
    =
    M_{\mathrm{repair}}
    \left(
    h_k^{(t)},
    u_k^{(t)},
    \mathcal{A}^{(t)}
    \right).
    \label{eq:repair}
\end{equation}

Explicitly specifying the intervention space constrains the optimizer's
search. For example, if an evaluator expects a particular tool but the
workflow declares a different tool name, SWO directs the repair toward the
scaffold or tool configuration rather than introducing additional prompt
instructions. Conversely, if routing occurs before required information has
been collected, a localized prompt or control-flow modification may be more
appropriate.

\subsection{Cross-Iteration Optimization Memory}
\label{sec:optimization_memory}

Agent optimization is inherently sequential: whether a candidate intervention
should be considered at iteration $t+1$ depends on what has already been
attempted in previous iterations. SWO therefore maintains a structured
optimization history:
\begin{equation}
    \mathcal{H}^{(t)}
    =
    \{
    H^{(1)},
    \ldots,
    H^{(t-1)}
    \}.
    \label{eq:history}
\end{equation}

Rather than storing previous trajectories as unstructured conversational
context, SWO maintains three complementary artifacts.

\paragraph{Optimization ledger. $\mathcal{H}_{\mathrm{traj}}$}
An append-only global ledger summarizes the complete optimization trajectory.
For each iteration, it records the baseline score, selected repair priority,
resulting score, and observed performance change.

\paragraph{Evaluation design report. $\mathcal{H}_{\mathrm{plan}}$}
For each iteration, SWO records the current evaluation state, including the
pass rate, failure clusters, candidate fixes, an ordered implementation
backlog, and the selected intervention.

\paragraph{Revision log. $\mathcal{H}_{\mathrm{evidence}}$}
The revision log contains implementation-level evidence for each applied
modification. It associates a repaired failure cluster with the affected
evaluation cases, hypothesized root cause, concrete file or configuration
changes, and before-and-after evaluation evidence.

These artifacts can be interpreted as maintaining three complementary forms
of memory:
\begin{equation}
    \mathcal{H}
    =
    \underbrace{\mathcal{H}_{\mathrm{traj}}}_{\text{trajectory}}
    +
    \underbrace{\mathcal{H}_{\mathrm{plan}}}_{\text{plan}}
    +
    \underbrace{\mathcal{H}_{\mathrm{evidence}}}_{\text{evidence}}.
\end{equation}

At iteration $t$, the meta-agent is therefore conditioned not only on the
current failures but also on prior interventions and their measured outcomes:
\begin{equation}
    \delta^{(t)}
    =
    M_{\mathrm{repair}}
    \left(
    \mathcal{A}^{(t)},
    \mathcal{F}^{(t)},
    \mathcal{U},
    \mathcal{H}^{(t)}
    \right).
\end{equation}

This memory helps prevent several common failure modes of unconstrained
self-optimization. In particular, the optimizer can identify previously
attempted interventions that produced little or no improvement, avoid
repeatedly proposing equivalent fixes, detect regressions introduced by later
modifications, and preserve changes that were empirically validated in earlier
iterations.

\begin{algorithm}[t]
\scriptsize
\caption{Structured Workflow Optimization (SWO)}
\label{alg:swo}
\begin{algorithmic}[1]

\Require Initial agent $\mathcal{A}^{(0)}$, evaluation suite $\mathcal{D}$,
evaluator $E$, editable surfaces $\mathcal{U}$,
meta-agent $M$, optimization budget $T$

\Ensure Optimized agent $\mathcal{A}^{\star}$

\State $\mathcal{H}^{(0)} \gets \emptyset$

\For{$t = 0, \dots, T-1$}

    \State $\mathcal{E}^{(t)}
    \gets E(\mathcal{A}^{(t)}, \mathcal{D})$

    \If{stopping criterion is satisfied}
        \State \Return $\mathcal{A}^{(t)}$
    \EndIf

    \State $\mathcal{F}^{(t)}
        \gets \mathrm{ClusterFailures}(\mathcal{E}^{(t)})$
        \Comment{normalize and group failure evidence}

    \State $\{h_k^{(t)}\}
        \gets M_{\mathrm{diag}}
        \left(
        \mathcal{F}^{(t)},
        \mathcal{A}^{(t)}
        \right)$
        \Comment{infer root-cause hypotheses}

    \State Select prioritized failure cluster
    $F_{k^\star}^{(t)}$ with hypothesis $h_{k^\star}^{(t)}$

    \State $u^{(t)}
        \gets M_{\mathrm{select\text{-}surface}}
        \left(
        h_{k^\star}^{(t)},
        \mathcal{A}^{(t)},
        \mathcal{U}
        \right)$
        \Comment{select the target editable surface}

    \State $\delta^{(t)}
        \gets M_{\mathrm{repair}}
        \left(
        h_{k^\star}^{(t)},
        u^{(t)},
        \mathcal{A}^{(t)},
        \mathcal{H}^{(t)}
        \right)$
        \Comment{generate a localized repair}

    \State $\mathcal{A}^{(t+1)}
        \gets
        M_{\mathrm{apply}}
        \left(
        \mathcal{A}^{(t)},
        \delta^{(t)}
        \right)$

    \State $\mathcal{E}^{(t+1)}
        \gets E(\mathcal{A}^{(t+1)}, \mathcal{D})$

    \State $\mathcal{H}^{(t+1)}
        \gets
        \mathrm{UpdateHistory}
        \left(
        \mathcal{H}^{(t)},
        \delta^{(t)},
        \mathcal{E}^{(t)},
        \mathcal{E}^{(t+1)}
        \right)$
        \Comment{record the repair and evaluation outcome}

\EndFor

\State \Return $\mathcal{A}^{(T)}$

\end{algorithmic}
\end{algorithm}
\section{Experiment}
\label{sec:experiment}

\subsection{Experimental Setup}
\label{sec:experimental_setup}

We evaluate SWO on customer-service agents from the $\tau$-bench benchmark
family and VitaBench. For the $\tau$-bench family, we use the Airline, Retail,
Telecom, and Banking-Knowledge domains. The subject agents are GPT-5.4 Nano%
\footnote{GPT-5.4 Nano: \url{https://cursor.com/docs/models/gpt-5-4-nano}}
and Kimi K2.6~\cite{kimiteam2026kimik2openagentic}; GPT-4o is used as the
user simulator, and Claude Opus 4.6 are used as meta-optimizer
backbones.

At each optimization iteration, we evaluate all tasks using three independent
interaction trials and report Pass$^1$ and Pass$^3$. The optimization budget
varies across settings and is reported in the corresponding tables. Token
usage includes only optimization-related LLM calls.

\paragraph{Baseline.}
The no-SWO baseline uses the same meta-optimizer, subject agent, evaluation
suite, and repository access as SWO, but does not receive structured failure
clustering, editable-surface guidance, or cross-iteration optimization memory.

\paragraph{Optimization procedure.}
SWO iteratively diagnoses failures, selects an editable surface, applies a
localized repair, and re-evaluates the workflow. Optimization stops when the
iteration budget is exhausted, no actionable failure remains, or Pass$^1$
fails to improve for two consecutive iterations without a new intervention.
Unless otherwise specified, we report the final workflow in the optimization
trajectory.

\paragraph{Editable surfaces.}
SWO exposes workflow scaffolding, prompts, tool interfaces, and executable
code as editable surfaces. In our experiments, most interventions occur on
policy/prompt and routing surfaces, while tool-interface and code edits are
less frequent.
\begin{table}[t]
\centering
\scriptsize
\setlength{\tabcolsep}{2.5pt}
\renewcommand{\arraystretch}{1.2}
\caption{
Performance of SWO and the no-SWO baseline across customer-service
domains from the $\tau$-bench benchmark family, including Airline,
Retail, Telecom, and Banking-Knowledge. We evaluate two subject models:
GPT-5.4 Nano and Kimi K2.6.
}
\label{tab:taubenchresults}
\begin{tabular}{lllcccc}
\toprule
\textbf{Scenario}
& \textbf{Subject}
& \textbf{Method}
& \textbf{Pass$^1$}
& \textbf{Pass$^3$}
& \textbf{\#loops}
& \textbf{\#tokens} \\
\midrule

Airline
& GPT-5.4 Nano
& w/o SWO
& 50.0 $\rightarrow$ 51.2 {\color{green!50!black}(+1.2)}
& 13.3 $\rightarrow$ 26.7 {\color{green!50!black}(+13.4)}
& 10
& 14.3M \\

&
& w/ SWO
& 50.0 $\rightarrow$ 54.0 {\color{green!50!black}(+4.0)}
& 13.3 $\rightarrow$ 38.0 {\color{green!50!black}(+24.7)}
& 5
& 5.8M \\
\cmidrule{2-7}

&
Kimi K2.6
& w/o SWO
& 79.3 $\rightarrow$ 82.3 {\color{green!50!black}(+3.0)}
& 64.0 $\rightarrow$ 70.0 {\color{green!50!black}(+6.0)}
& 5
& 8.74M \\

&
& w/ SWO
& 79.3 $\rightarrow$ 84.0 {\color{green!50!black}(+4.7)}
& 64.0 $\rightarrow$ 74.0 {\color{green!50!black}(+10.0)}
& 5
& 6.13M \\

\midrule

Retail
& GPT-5.4 Nano
& w/o SWO
& 43.6 $\rightarrow$ 49.5 {\color{green!50!black}(+5.9)}
& 17.5 $\rightarrow$ 31.1 {\color{green!50!black}(+13.6)}
& 10
& 8.1M \\

&
& w/ SWO
& 43.6 $\rightarrow$ 59.4 {\color{green!50!black}(+15.8)}
& 17.5 $\rightarrow$ 32.5 {\color{green!50!black}(+15.0)}
& 5
& 5.9M \\
\cmidrule{2-7}

&
Kimi K2.6
& w/o SWO
& 80.1 $\rightarrow$ 80.6 {\color{green!50!black}(+0.5)}
& 60.5 $\rightarrow$ 59.6 {\color{red!70!black}(-0.9)}
& 5
& 34.0M \\

&
& w/ SWO
& 80.1 $\rightarrow$ 83.6 {\color{green!50!black}(+3.5)}
& 60.5 $\rightarrow$ 65.8 {\color{green!50!black}(+5.3)}
& 5
& 24.2M \\

\midrule

Telecom
& GPT-5.4 Nano
& w/o SWO
& 31.0 $\rightarrow$ 35.6 {\color{green!50!black}(+4.6)}
& 10.2 $\rightarrow$ 13.1 {\color{green!50!black}(+2.9)}
& 10
& 10.5M \\

&
& w/ SWO
& 31.0 $\rightarrow$ 52.0 {\color{green!50!black}(+21.0)}
& 10.2 $\rightarrow$ 15.8 {\color{green!50!black}(+5.6)}
& 7
& 9.7M \\
\cmidrule{2-7}

&
Kimi K2.6
& w/o SWO
& 65.9 $\rightarrow$ 70.3 {\color{green!50!black}(+4.4)}
& 57.4 $\rightarrow$ 63.3 {\color{green!50!black}(+5.9)}
& 5
& 9.0M \\

&
& w/ SWO
& 65.9 $\rightarrow$ 72.7 {\color{green!50!black}(+6.8)}
& 57.4 $\rightarrow$ 66.4 {\color{green!50!black}(+9.0)}
& 5
& 7.4M \\

\midrule

\multirow{4}{*}{\shortstack{Banking-\\Knowledge}}
& GPT-5.4 Nano
& w/o SWO
& 2.7 $\rightarrow$ 3.4 {\color{green!50!black}(+0.7)}
& 2.0 $\rightarrow$ 3.1 {\color{green!50!black}(+1.1)}
& 5
& 110M \\

&
& w/ SWO
& 2.7 $\rightarrow$ 4.2 {\color{green!50!black}(+1.5)}
& 2.0 $\rightarrow$ 3.5 {\color{green!50!black}(+1.5)}
& 5
& 98.4M \\
\cmidrule{2-7}

&
Kimi K2.6
& w/o SWO
& 17.1 $\rightarrow$ 17.1 (+0.0)
& 10.3 $\rightarrow$ 8.2 {\color{red!70!black}(-2.1)}
& 5
& 93.0M \\

&
& w/ SWO
& 17.1 $\rightarrow$ 21.3 {\color{green!50!black}(+3.8)}
& 10.3 $\rightarrow$ 13.6 {\color{green!50!black}(+3.3)}
& 5
& 80.0M \\

\bottomrule
\end{tabular}
\end{table}

\subsection{Experimental Results}
\label{sec:experimental_results}

\paragraph{Results on the $\tau$-bench benchmark family.}
Table~\ref{tab:taubenchresults} summarizes the optimization results across
the evaluated domains and subject models. Overall, SWO achieves larger
performance gains than native self-optimization while generally requiring
fewer optimization iterations.
For GPT-5.4 Nano on Airline, SWO improves Pass$^1$ from 50.0 to 54.0
$(+4.0)$, compared with a gain of only $+1.2$ without SWO. The difference
is particularly pronounced on Telecom, where SWO improves Pass$^1$ from
31.0 to 52.0 $(+21.0)$, compared with 31.0 to 35.6 $(+4.6)$ for the
no-SWO baseline. On Retail, SWO similarly provides a substantially larger
Pass$^1$ improvement $(+15.8$ vs.\ $+5.9)$. On Banking-Knowledge, SWO
also provides larger Pass$^1$ gains for both subject models, although the
absolute task success remains substantially lower than in the other domains.
For the stronger Kimi K2.6 subject model, SWO consistently achieves larger
Pass$^1$ gains than the no-SWO baseline across all evaluated domains.
Moreover, on Retail and Banking-Knowledge, the no-SWO baseline decreases
Pass$^3$ by $0.9$ and $2.1$ points, respectively, whereas SWO improves
Pass$^3$ by $5.3$ and $3.3$ points.

\begin{table}[t]
\centering
\scriptsize
\setlength{\tabcolsep}{3pt}
\renewcommand{\arraystretch}{1.0}
\caption{
Performance of SWO and the no-SWO baseline on VitaBench across three
scenarios: Delivery, Instore, and OTA. We evaluate two subject models:
GPT-5.4 Nano and Kimi K2.6.
}
\label{tab:vita_bench_results}
\begin{tabular}{llcccc}
\toprule
\textbf{Subject}
& \textbf{Method}
& \multicolumn{4}{c}{\textbf{Delivery}} \\
\cmidrule{3-6}
&
&
\textbf{Pass$^1$}
& \textbf{Pass$^3$}
& \textbf{\#loops}
& \textbf{\#tokens} \\
\midrule

&
w/o SWO
& 16.7 $\rightarrow$ 11.0 {\color{red!70!black}(-5.7)}
& 9.0 $\rightarrow$ 8.0 {\color{red!70!black}(-1.0)}
& 5
& 155.8M \\

&
w/ SWO
& 16.7 $\rightarrow$ 22.7 {\color{green!50!black}(+6.0)}
& 9.0 $\rightarrow$ 16.0 {\color{green!50!black}(+7.0)}
& 3
& 133.9M \\

\cmidrule{3-6}
&
&
\multicolumn{4}{c}{\textbf{Instore}} \\
\cmidrule{3-6}

&
&
\textbf{Pass$^1$}
& \textbf{Pass$^3$}
& \textbf{\#loops}
& \textbf{\#tokens} \\

&
w/o SWO
& 18.0 $\rightarrow$ 15.0 {\color{red!70!black}(-3.0)}
& 1.0 $\rightarrow$ 1.0 (+0.0)
& 5
& 282.7M \\

&
w/ SWO
& 18.0 $\rightarrow$ 20.0 {\color{green!50!black}(+2.0)}
& 1.0 $\rightarrow$ 3.0 {\color{green!50!black}(+2.0)}
& 5
& 272.1M \\

\cmidrule{3-6}
&
&
\multicolumn{4}{c}{\textbf{OTA}} \\
\cmidrule{3-6}

&
&
\textbf{Pass$^1$}
& \textbf{Pass$^3$}
& \textbf{\#loops}
& \textbf{\#tokens} \\

&
w/o SWO
& 6.3 $\rightarrow$ 11.0 {\color{green!50!black}(+4.7)}
& 0.3 $\rightarrow$ 1.3 {\color{green!50!black}(+1.0)}
& 5
& 892.7M \\

\multirow{-10}{*}{GPT-5.4 Nano}
&
w/ SWO
& 6.3 $\rightarrow$ 13.0 {\color{green!50!black}(+6.7)}
& 0.3 $\rightarrow$ 3.0 {\color{green!50!black}(+2.7)}
& 5
& 524.7M \\

\midrule

&
&
\multicolumn{4}{c}{\textbf{Delivery}} \\
\cmidrule{3-6}

&
&
\textbf{Pass$^1$}
& \textbf{Pass$^3$}
& \textbf{\#loops}
& \textbf{\#tokens} \\

&
w/o SWO
& 56.0 $\rightarrow$ 57.0 {\color{green!50!black}(+1.0)}
& 30.7 $\rightarrow$ 29.4 {\color{red!70!black}(-1.3)}
& 5
& 93.2M \\

&
w/ SWO
& 56.0 $\rightarrow$ 58.8 {\color{green!50!black}(+2.8)}
& 30.7 $\rightarrow$ 32.3 {\color{green!50!black}(+1.6)}
& 5
& 85.6M \\

\cmidrule{3-6}
&
&
\multicolumn{4}{c}{\textbf{Instore}} \\
\cmidrule{3-6}

&
&
\textbf{Pass$^1$}
& \textbf{Pass$^3$}
& \textbf{\#loops}
& \textbf{\#tokens} \\

&
w/o SWO
& 61.0 $\rightarrow$ 62.3 {\color{green!50!black}(+1.3)}
& 37.2 $\rightarrow$ 42.7 {\color{green!50!black}(+5.5)}
& 5
& 115.8M \\

&
w/ SWO
& 61.0 $\rightarrow$ 65.0 {\color{green!50!black}(+4.0)}
& 37.2 $\rightarrow$ 45.0 {\color{green!50!black}(+7.8)}
& 5
& 76.5M \\

\cmidrule{3-6}
&
&
\multicolumn{4}{c}{\textbf{OTA}} \\
\cmidrule{3-6}

&
&
\textbf{Pass$^1$}
& \textbf{Pass$^3$}
& \textbf{\#loops}
& \textbf{\#tokens} \\

&
w/o SWO
& 42.0 $\rightarrow$ 41.2 {\color{red!70!black}(-0.8)}
& 21.7 $\rightarrow$ 20.2 {\color{red!70!black}(-1.5)}
& 5
& 125.8M \\

\multirow{-10}{*}{Kimi K2.6}
&
w/ SWO
& 42.0 $\rightarrow$ 43.2 {\color{green!50!black}(+1.2)}
& 21.7 $\rightarrow$ 23.0 {\color{green!50!black}(+1.3)}
& 5
& 118.4M \\

\bottomrule
\end{tabular}
\end{table}

\paragraph{Results on VitaBench.}
Table~\ref{tab:vita_bench_results} reports results on VitaBench across
Delivery, Instore, and OTA scenarios. Overall, SWO provides more consistent
performance improvements than the no-SWO baseline while generally reducing
token usage.
For GPT-5.4 Nano on Delivery, the no-SWO baseline decreases Pass$^1$ from
16.7 to 11.0 $(-5.7)$ and Pass$^3$ from 9.0 to 8.0 $(-1.0)$, whereas
SWO improves them by $+6.0$ and $+7.0$, respectively, using only three
optimization iterations. On Instore, the no-SWO baseline decreases Pass$^1$
by $3.0$ points, whereas SWO improves both Pass$^1$ and Pass$^3$ by
$+2.0$. On OTA, SWO achieves larger gains than the baseline, improving
Pass$^1$/Pass$^3$ by $+6.7/+2.7$ compared with $+4.7/+1.0$, while
reducing token usage from $892.7$M to $524.7$M.
The same trend holds for Kimi K2.6. On Delivery, SWO improves
Pass$^1$/Pass$^3$ by $+2.8/+1.6$, whereas the no-SWO baseline improves
Pass$^1$ by only $+1.0$ and decreases Pass$^3$ by $1.3$ points.
On Instore, SWO achieves gains of $+4.0/+7.8$, compared with
$+1.3/+5.5$ without SWO, while reducing token usage from $115.8$M to
$76.5$M. On OTA, the no-SWO baseline decreases both metrics, whereas SWO
improves Pass$^1$ by $+1.2$ and Pass$^3$ by $+1.3$.
These results show that SWO provides more reliable optimization across
different agent environments and subject-model strengths while generally
requiring fewer optimization iterations or fewer optimization tokens than
native self-optimization.
\section{Ablation Study}

\begin{figure}[t]
    \centering

    \begin{minipage}{0.47\textwidth}
        \centering
        \includegraphics[width=\linewidth]{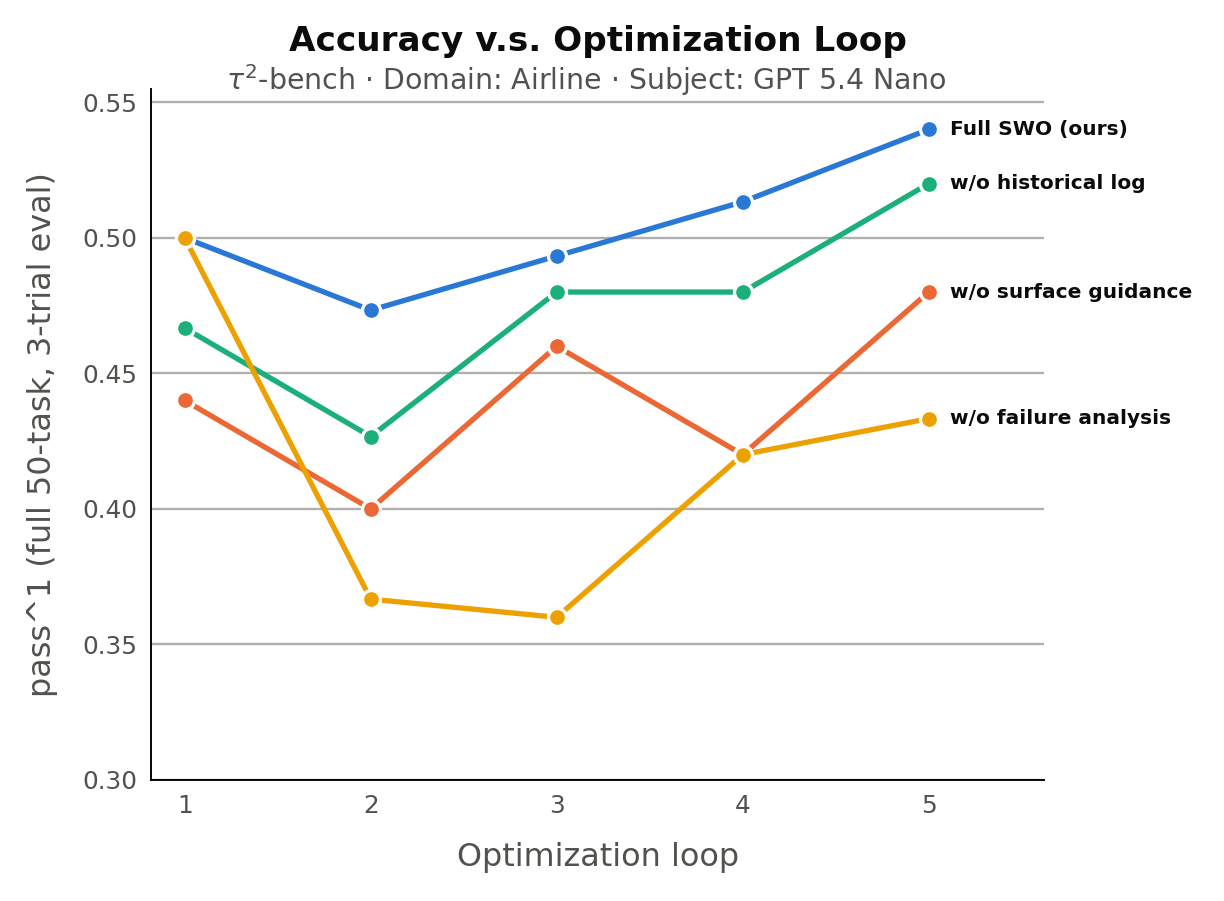}
    \end{minipage}
    \hfill
    \begin{minipage}{0.47\textwidth}
        \centering
        \includegraphics[width=\linewidth]{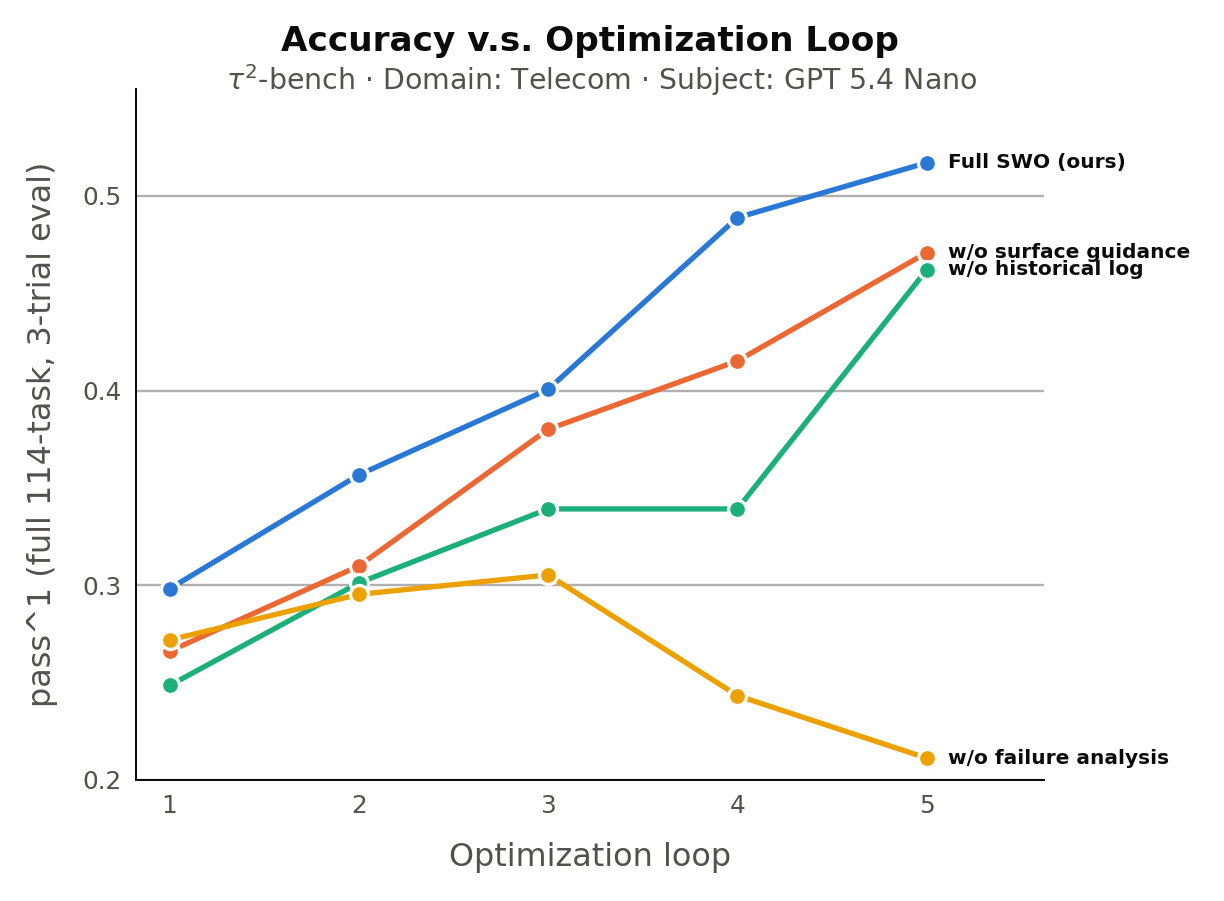}
    \end{minipage}

    \caption{
    Component-wise ablation of SWO on the Airline and Telecom domains of
    $\tau^2$-bench using GPT-5.4 Nano. We compare full SWO against variants
    without historical logs, surface guidance, and failure analysis.
    Full SWO achieves the highest final Pass$^1$ in both domains, while
    removing failure analysis results in the largest performance degradation.
    }
    \label{fig:component-analysis}
\end{figure}

\subsection{Analysis of Different Components in SWO}

To understand the contribution of each SWO component, we conduct a
component-wise ablation study on the Airline and Telecom domains of
$\tau^2$-bench using GPT-5.4 Nano. As shown in
Figure~\ref{fig:component-analysis}, full SWO achieves the highest final
Pass$^1$ in both domains. Removing the historical log or surface guidance
consistently reduces performance, while removing failure analysis causes the
largest degradation, especially on Telecom. These results suggest that the
three components are complementary: failure analysis identifies
\emph{what} went wrong, surface guidance determines \emph{where} to
intervene, and historical logs help avoid repeated or ineffective repairs.
We provide additional analysis of repair efficiency and train-to-test
generalization in Appendix~\ref{appdx:fullswo-vs-noswo} and
Appendix~\ref{appdx:heldout-analysis}, respectively.
\section{Conclusion}

We introduce Structured Workflow Optimization (SWO), an evaluation-driven
framework for improving LLM-agent workflows beyond prompt-only optimization.
SWO structures agent optimization around three components: structured failure
diagnosis, explicit editable-surface search and repair, and cross-iteration
optimization memory. Together, these components address three key limitations
of native self-optimization: incorrect failure attribution, unconstrained
intervention search, and repeated or regressive edits across iterations.
Across the $\tau$-bench benchmark family and VitaBench, SWO consistently
improves agent performance and generally requires fewer optimization
iterations and fewer tokens than native self-optimization. Our ablation
results further show that the three components are complementary, with the
full framework achieving the highest final performance across the evaluated
settings.

\section{Responsible-Use Statement}

\paragraph{Potential Societal Impacts.}
SWO is designed to improve the reliability and efficiency of agentic systems
by automatically diagnosing failures and modifying agent workflows. While
this can reduce manual engineering effort and improve robustness, it may also
increase the capabilities and autonomy of deployed agents, including in
settings where erroneous or unsafe behavior can have real-world consequences.
In particular, automated workflow optimization could reinforce undesirable
behaviors if the evaluation suite is incomplete, biased, or misaligned with
deployment requirements. Localized improvements on benchmark tasks may also
introduce regressions on unseen cases, while persistent optimization memory
may preserve incorrect assumptions or overfit to recurring evaluator
artifacts.

\paragraph{Potential Mitigations.}
We therefore recommend several safeguards. First, optimization should be
restricted to explicitly authorized editable surfaces, with high-impact
changes to tools, routing logic, or executable code subject to human review
before deployment. Second, candidate revisions should be validated not only
on the targeted failure clusters but also on regression and held-out test
suites to detect unintended side effects. Third, infrastructure failures,
noisy evaluator judgments, and ambiguous failure signals should be
distinguished from actionable agent failures rather than directly triggering
workflow modifications. Finally, optimization histories and revision logs
should be retained to support auditing, rollback, and attribution of
performance changes. These safeguards are particularly important when SWO is
applied to high-stakes domains or to agents with access to external systems.



{
\small

\bibliography{neurips_2026}

@misc{agrawal2026gepareflectivepromptevolution,
      title={GEPA: Reflective Prompt Evolution Can Outperform Reinforcement Learning}, 
      author={Lakshya A Agrawal and Shangyin Tan and Dilara Soylu and Noah Ziems and Rishi Khare and Krista Opsahl-Ong and Arnav Singhvi and Herumb Shandilya and Michael J Ryan and Meng Jiang and Christopher Potts and Koushik Sen and Alexandros G. Dimakis and Ion Stoica and Dan Klein and Matei Zaharia and Omar Khattab},
      year={2026},
      eprint={2507.19457},
      archivePrefix={arXiv},
      primaryClass={cs.CL},
      url={https://arxiv.org/abs/2507.19457}, 
}

@misc{opsahlong2024optimizinginstructionsdemonstrationsmultistage,
      title={Optimizing Instructions and Demonstrations for Multi-Stage Language Model Programs}, 
      author={Krista Opsahl-Ong and Michael J Ryan and Josh Purtell and David Broman and Christopher Potts and Matei Zaharia and Omar Khattab},
      year={2024},
      eprint={2406.11695},
      archivePrefix={arXiv},
      primaryClass={cs.CL},
      url={https://arxiv.org/abs/2406.11695}, 
}

@inproceedings{khattab2024dspy,
  title={DSPy: Compiling Declarative Language Model Calls into Self-Improving Pipelines},
  author={Khattab, Omar and Singhvi, Arnav and Maheshwari, Paridhi and Zhang, Zhiyuan and Santhanam, Keshav and Vardhamanan, Sri and Haq, Saiful and Sharma, Ashutosh and Joshi, Thomas T. and Moazam, Hanna and Miller, Heather and Zaharia, Matei and Potts, Christopher},
  journal={The Twelfth International Conference on Learning Representations},
  year={2024}
}

@misc{zhang2025aflowautomatingagenticworkflow,
      title={AFlow: Automating Agentic Workflow Generation}, 
      author={Jiayi Zhang and Jinyu Xiang and Zhaoyang Yu and Fengwei Teng and Xionghui Chen and Jiaqi Chen and Mingchen Zhuge and Xin Cheng and Sirui Hong and Jinlin Wang and Bingnan Zheng and Bang Liu and Yuyu Luo and Chenglin Wu},
      year={2025},
      eprint={2410.10762},
      archivePrefix={arXiv},
      primaryClass={cs.AI},
      url={https://arxiv.org/abs/2410.10762}, 
}

@misc{zhao2025a2flowautomatingagenticworkflow,
      title={$A^2Flow:$ Automating Agentic Workflow Generation via Self-Adaptive Abstraction Operators}, 
      author={Mingming Zhao and Xiaokang Wei and Yuanqi Shao and Kaiwen Zhou and Lin Yang and Siwei Rao and Junhui Zhan and Zhitang Chen},
      year={2025},
      eprint={2511.20693},
      archivePrefix={arXiv},
      primaryClass={cs.AI},
      url={https://arxiv.org/abs/2511.20693}, 
}

@misc{yang2024largelanguagemodelsoptimizers,
      title={Large Language Models as Optimizers}, 
      author={Chengrun Yang and Xuezhi Wang and Yifeng Lu and Hanxiao Liu and Quoc V. Le and Denny Zhou and Xinyun Chen},
      year={2024},
      eprint={2309.03409},
      archivePrefix={arXiv},
      primaryClass={cs.LG},
      url={https://arxiv.org/abs/2309.03409}, 
}

@article{liu2023agentbench,
  title   = {AgentBench: Evaluating LLMs as Agents},
  author  = {Xiao Liu and Hao Yu and Hanchen Zhang and Yifan Xu and Xuanyu Lei and Hanyu Lai and Yu Gu and Hangliang Ding and Kaiwen Men and Kejuan Yang and Shudan Zhang and Xiang Deng and Aohan Zeng and Zhengxiao Du and Chenhui Zhang and Sheng Shen and Tianjun Zhang and Yu Su and Huan Sun and Minlie Huang and Yuxiao Dong and Jie Tang},
  year    = {2023},
  journal = {arXiv preprint arXiv: 2308.03688}
}

@misc{mialon2023gaiabenchmarkgeneralai,
      title={GAIA: a benchmark for General AI Assistants}, 
      author={Grégoire Mialon and Clémentine Fourrier and Craig Swift and Thomas Wolf and Yann LeCun and Thomas Scialom},
      year={2023},
      eprint={2311.12983},
      archivePrefix={arXiv},
      primaryClass={cs.CL},
      url={https://arxiv.org/abs/2311.12983}, 
}

@article{shi2026tau,
  title={$\tau$-Knowledge: Evaluating Conversational Agents over Unstructured Knowledge},
  author={Shi, Quan and Zytek, Alexandra and Razavi, Pedram and Narasimhan, Karthik and Barres, Victor},
  journal={arXiv preprint arXiv:2603.04370},
  year={2026}
}

@misc{barres2025tau2,
      title={$\tau^2$-Bench: Evaluating Conversational Agents in a Dual-Control Environment}, 
      author={Victor Barres and Honghua Dong and Soham Ray and Xujie Si and Karthik Narasimhan},
      year={2025},
      eprint={2506.07982},
      archivePrefix={arXiv},
      primaryClass={cs.AI},
      url={https://arxiv.org/abs/2506.07982}, 
}

@misc{yao2024tau,
      title={$\tau$-bench: A Benchmark for Tool-Agent-User Interaction in Real-World Domains}, 
      author={Shunyu Yao and Noah Shinn and Pedram Razavi and Karthik Narasimhan},
      year={2024},
      eprint={2406.12045},
      archivePrefix={arXiv},
      primaryClass={cs.AI},
      url={https://arxiv.org/abs/2406.12045}, 
}

@article{he2025vitabench,
    title={VitaBench: Benchmarking LLM Agents with Versatile Interactive Tasks in Real-world Applications}, 
    author={He, Wei and Sun, Yueqing and Hao, Hongyan and Hao, Xueyuan and Xia, Zhikang and Gu, Qi and Han, Chengcheng and Zhao, Dengchang and Su, Hui and Zhang, Kefeng and Gao, Man and Su, Xi and Cai, Xiaodong and Cai, Xunliang and Yang, Yu and Zhao, Yunke},
    journal={arXiv preprint arXiv:2509.26490},
    year={2025}
}

@misc{geng2025realmbenchbenchmarkevaluatingmultiagent,
  title={REALM-Bench: A Benchmark for Evaluating Multi-Agent Systems on Real-world, Dynamic Planning and Scheduling Tasks},
  author={Longling Geng and Edward Y. Chang},
  year={2025},
  eprint={2502.18836},
  archivePrefix={arXiv},
  primaryClass={cs.AI},
  url={https://arxiv.org/abs/2502.18836},
}

@misc{kimiteam2026kimik2openagentic,
      title={Kimi K2: Open Agentic Intelligence}, 
      author={Kimi Team and Yifan Bai and Yiping Bao and Y. Charles and Cheng Chen and Guanduo Chen and Haiting Chen and Huarong Chen and Jiahao Chen and Ningxin Chen and Ruijue Chen and Yanru Chen and Yuankun Chen and Yutian Chen and Zhuofu Chen and Jialei Cui and Hao Ding and Mengnan Dong and Angang Du and Chenzhuang Du and Dikang Du and Yulun Du and Yu Fan and Yichen Feng and Kelin Fu and Bofei Gao and Chenxiao Gao and Hongcheng Gao and Peizhong Gao and Tong Gao and Yuyao Ge and Shangyi Geng and Qizheng Gu and Xinran Gu and Longyu Guan and Haiqing Guo and Jianhang Guo and Xiaoru Hao and Tianhong He and Weiran He and Wenyang He and Yunjia He and Chao Hong and Hao Hu and Yangyang Hu and Zhenxing Hu and Weixiao Huang and Zhiqi Huang and Zihao Huang and Tao Jiang and Zhejun Jiang and Xinyi Jin and Yongsheng Kang and Guokun Lai and Cheng Li and Fang Li and Haoyang Li and Ming Li and Wentao Li and Yang Li and Yanhao Li and Yiwei Li and Zhaowei Li and Zheming Li and Hongzhan Lin and Xiaohan Lin and Zongyu Lin and Chengyin Liu and Chenyu Liu and Hongzhang Liu and Jingyuan Liu and Junqi Liu and Liang Liu and Shaowei Liu and T. Y. Liu and Tianwei Liu and Weizhou Liu and Yangyang Liu and Yibo Liu and Yiping Liu and Yue Liu and Zhengying Liu and Enzhe Lu and Haoyu Lu and Lijun Lu and Yashuo Luo and Shengling Ma and Xinyu Ma and Yingwei Ma and Shaoguang Mao and Jie Mei and Xin Men and Yibo Miao and Siyuan Pan and Yebo Peng and Ruoyu Qin and Zeyu Qin and Bowen Qu and Zeyu Shang and Lidong Shi and Shengyuan Shi and Feifan Song and Jianlin Su and Zhengyuan Su and Lin Sui and Xinjie Sun and Flood Sung and Yunpeng Tai and Heyi Tang and Jiawen Tao and Qifeng Teng and Chaoran Tian and Chensi Wang and Dinglu Wang and Feng Wang and Hailong Wang and Haiming Wang and Jianzhou Wang and Jiaxing Wang and Jinhong Wang and Shengjie Wang and Shuyi Wang and Si Wang and Xinyuan Wang and Yao Wang and Yejie Wang and Yiqin Wang and Yuxin Wang and Yuzhi Wang and Zhaoji Wang and Zhengtao Wang and Zhengtao Wang and Zhexu Wang and Chu Wei and Qianqian Wei and Haoning Wu and Wenhao Wu and Xingzhe Wu and Yuxin Wu and Chenjun Xiao and Jin Xie and Xiaotong Xie and Weimin Xiong and Boyu Xu and Jinjing Xu and L. H. Xu and Lin Xu and Suting Xu and Weixin Xu and Xinran Xu and Yangchuan Xu and Ziyao Xu and Jing Xu and Jing Xu and Junjie Yan and Yuzi Yan and Hao Yang and Xiaofei Yang and Yi Yang and Ying Yang and Zhen Yang and Zhilin Yang and Zonghan Yang and Haotian Yao and Xingcheng Yao and Wenjie Ye and Zhuorui Ye and Bohong Yin and Longhui Yu and Enming Yuan and Hongbang Yuan and Mengjie Yuan and Siyu Yuan and Haobing Zhan and Dehao Zhang and Hao Zhang and Wanlu Zhang and Xiaobin Zhang and Yadong Zhang and Yangkun Zhang and Yichi Zhang and Yizhi Zhang and Yongting Zhang and Yu Zhang and Yutao Zhang and Yutong Zhang and Zheng Zhang and Haotian Zhao and Yikai Zhao and Zijia Zhao and Huabin Zheng and Shaojie Zheng and Longguang Zhong and Jianren Zhou and Xinyu Zhou and Zaida Zhou and Jinguo Zhu and Zhen Zhu and Weiyu Zhuang and Xinxing Zu},
      year={2026},
      eprint={2507.20534},
      archivePrefix={arXiv},
      primaryClass={cs.LG},
      url={https://arxiv.org/abs/2507.20534}, 
}

@misc{xia2024agentlessdemystifyingllmbasedsoftware,
      title={Agentless: Demystifying LLM-based Software Engineering Agents}, 
      author={Chunqiu Steven Xia and Yinlin Deng and Soren Dunn and Lingming Zhang},
      year={2024},
      eprint={2407.01489},
      archivePrefix={arXiv},
      primaryClass={cs.SE},
      url={https://arxiv.org/abs/2407.01489}, 
}

@misc{liu2025largelanguagemodelbasedagents,
      title={Large Language Model-Based Agents for Software Engineering: A Survey}, 
      author={Junwei Liu and Kaixin Wang and Yixuan Chen and Xin Peng and Zhenpeng Chen and Lingming Zhang and Yiling Lou},
      year={2025},
      eprint={2409.02977},
      archivePrefix={arXiv},
      primaryClass={cs.SE},
      url={https://arxiv.org/abs/2409.02977}, 
}

@misc{xi2025surveyllmbaseddeepsearch,
      title={A Survey of LLM-based Deep Search Agents: Paradigm, Optimization, Evaluation, and Challenges}, 
      author={Yunjia Xi and Jianghao Lin and Yongzhao Xiao and Zheli Zhou and Rong Shan and Te Gao and Jiachen Zhu and Weiwen Liu and Yong Yu and Weinan Zhang},
      year={2025},
      eprint={2508.05668},
      archivePrefix={arXiv},
      primaryClass={cs.IR},
      url={https://arxiv.org/abs/2508.05668}, 
}

@misc{wu2023autogenenablingnextgenllm,
      title={AutoGen: Enabling Next-Gen LLM Applications via Multi-Agent Conversation}, 
      author={Qingyun Wu and Gagan Bansal and Jieyu Zhang and Yiran Wu and Beibin Li and Erkang Zhu and Li Jiang and Xiaoyun Zhang and Shaokun Zhang and Jiale Liu and Ahmed Hassan Awadallah and Ryen W White and Doug Burger and Chi Wang},
      year={2023},
      eprint={2308.08155},
      archivePrefix={arXiv},
      primaryClass={cs.AI},
      url={https://arxiv.org/abs/2308.08155}, 
}

@misc{guo2024largelanguagemodelbased,
      title={Large Language Model based Multi-Agents: A Survey of Progress and Challenges}, 
      author={Taicheng Guo and Xiuying Chen and Yaqi Wang and Ruidi Chang and Shichao Pei and Nitesh V. Chawla and Olaf Wiest and Xiangliang Zhang},
      year={2024},
      eprint={2402.01680},
      archivePrefix={arXiv},
      primaryClass={cs.CL},
      url={https://arxiv.org/abs/2402.01680}, 
}

@inproceedings{10.1145/3706598.3713581,
author = {Epperson, Will and Bansal, Gagan and Dibia, Victor C and Fourney, Adam and Gerrits, Jack and Zhu, Erkang (Eric) and Amershi, Saleema},
title = {Interactive Debugging and Steering of Multi-Agent AI Systems},
year = {2025},
isbn = {9798400713941},
publisher = {Association for Computing Machinery},
address = {New York, NY, USA},
url = {https://doi.org/10.1145/3706598.3713581},
doi = {10.1145/3706598.3713581},
booktitle = {Proceedings of the 2025 CHI Conference on Human Factors in Computing Systems},
articleno = {156},
numpages = {15},
location = {
},
series = {CHI '25}
}

@misc{chen2026failedtrajectoriesreliablellm,
      title={From Failed Trajectories to Reliable LLM Agents: Diagnosing and Repairing Harness Flaws}, 
      author={Mengzhuo Chen and Junjie Wang and Zhe Liu and Yawen Wang and Haiming Zheng and Qing Wang},
      year={2026},
      eprint={2606.06324},
      archivePrefix={arXiv},
      primaryClass={cs.SE},
      url={https://arxiv.org/abs/2606.06324}, 
}

@misc{ma2026doverinterventiondrivenautodebugging,
      title={DoVer: Intervention-Driven Auto Debugging for LLM Multi-Agent Systems}, 
      author={Ming Ma and Jue Zhang and Fangkai Yang and Yu Kang and Qingwei Lin and Saravan Rajmohan and Dongmei Zhang},
      year={2026},
      eprint={2512.06749},
      archivePrefix={arXiv},
      primaryClass={cs.AI},
      url={https://arxiv.org/abs/2512.06749}, 
}

@misc{saeidi2026famafailureawaremetaagenticframework,
      title={FAMA: Failure-Aware Meta-Agentic Framework for Open-Source LLMs in Interactive Tool Use Environments}, 
      author={Amir Saeidi and Venkatesh Mishra and Souradeep Mukhopadhyay and Gaowen Liu and Ali Payani and Jayanth Srinivasa and Chitta Baral},
      year={2026},
      eprint={2604.25135},
      archivePrefix={arXiv},
      primaryClass={cs.CL},
      url={https://arxiv.org/abs/2604.25135}, 
}

@article{agentdebug2025,
  title={Where LLM Agents Fail and How They Can Learn From Failures},
  author={Zhu, Kunlun and Liu, Zijia and Li, Bingxuan and Tian, Muxin and Yang Yingxuan and Zhang, Jiaxun and others},
  journal={arXiv preprint arXiv:2509.25370},
  year={2025}
}

@misc{ray2026tauvoicebenchmarkingfullduplexvoice,
      title={$\tau$-Voice: Benchmarking Full-Duplex Voice Agents on Real-World Domains}, 
      author={Soham Ray and Keshav Dhandhania and Victor Barres and Karthik Narasimhan},
      year={2026},
      eprint={2603.13686},
      archivePrefix={arXiv},
      primaryClass={cs.SD},
      url={https://arxiv.org/abs/2603.13686}, 
}
\bibliographystyle{plain}
}


\appendix
\clearpage
\section{Appendices}

\subsection{Analysis of Full SWO vs.\ no-SWO}
\label{appdx:fullswo-vs-noswo}

\begin{figure}[htbp]
    \centering
    \includegraphics[width=0.80\linewidth]{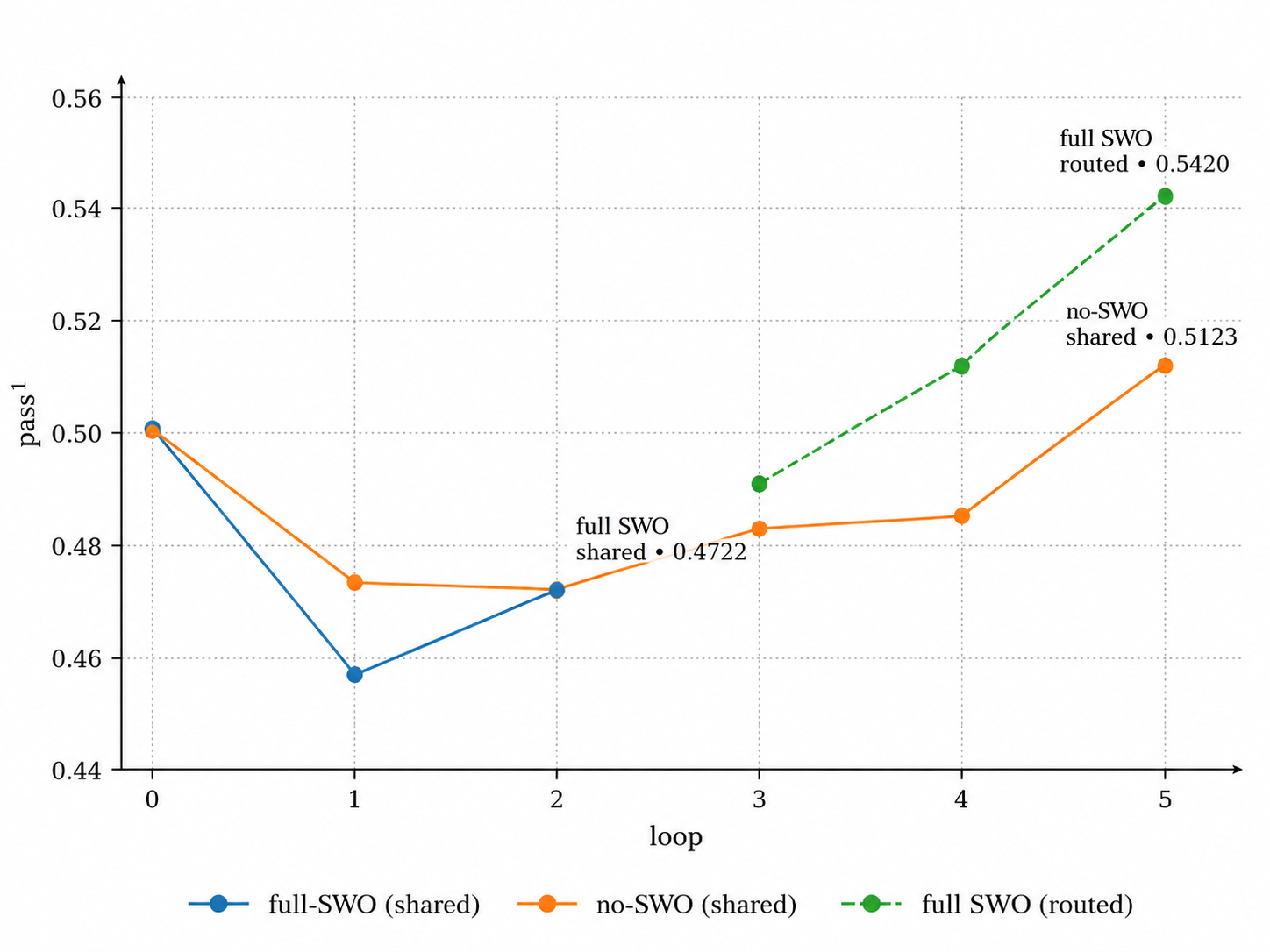}
    \caption{
    Analysis of Full SWO and no-SWO on $\tau^2$-bench Airline.
    Solid lines denote optimization with a shared policy, while the dashed
    line denotes the routed architecture introduced by Full SWO.
    Full SWO reaches Pass$^1$ of $0.5420$ after routing, compared with
    $0.5123$ for no-SWO after five optimization iterations.
    }
    \label{fig:ablation-loop}
\end{figure}

Figure~\ref{fig:ablation-loop} and
Table~\ref{tab:ablation-loop-detail} compare Full SWO with an optimizer in
which failure clustering, editable-surface guidance, and cross-iteration
memory are removed. The two variants start from nearly identical initial
performance, with Pass$^1$ of $0.5003$ for Full SWO and $0.5000$ for
no-SWO, and use the same subject model, task split, simulator, seed, and
optimization budget. Their optimization trajectories diverge as the repair
process proceeds.

With Full SWO, the first iteration applies a localized modification to the
cancellation policy, reducing Pass$^1$ from $0.5003$ to $0.4567$.
The second iteration modifies the corresponding modification policy and
partially recovers performance to $0.4722$. Rather than continuing to expand
the shared policy, SWO uses the accumulated failure evidence and optimization
history to change the intervention structure. At Loop~3, it transitions to a
routed architecture, improving Pass$^1$ to $0.4910$. Subsequent
routing-specific modifications increase performance to $0.5122$ at Loop~4
and $0.5420$ at Loop~5.

In contrast, the no-SWO optimizer continues modifying shared workflow
surfaces throughout all five iterations. It first revises the cancellation
policy, reaching Pass$^1$ of $0.4732$, and then modifies a tool docstring,
yielding $0.4722$. Subsequent modifications increase performance to $0.4830$
at Loop~3 and $0.4847$ at Loop~4. Finally, the optimizer modifies the global
\texttt{AGENT\_INSTRUCTION}, reaching $0.5123$ at Loop~5, which remains
below Full SWO's final performance of $0.5420$.

These trajectories highlight a qualitative difference between the two
optimizers. Full SWO uses structured failure evidence and cross-iteration
memory to move away from repeated shared-policy modifications and toward more
localized interventions through routing, whereas no-SWO continues to modify
broad shared surfaces.

\begin{table}[htbp]
\centering
\small
\setlength{\tabcolsep}{4pt}
\renewcommand{\arraystretch}{1.08}
\caption{
Optimization trajectory and corresponding agent modifications on
$\tau^2$-bench Airline.
}
\label{tab:ablation-loop-detail}
\begin{tabular}{clc|lc}
\toprule
\textbf{Loop}
& \textbf{Full SWO}
& \textbf{Pass$^1$}
& \textbf{w/o SWO}
& \textbf{Pass$^1$} \\
\midrule

0
& Initial agent
& 0.5003
& Initial agent
& 0.5000 \\

1
& \texttt{policy.md} $\S$Cancel
& 0.4567
& \texttt{policy.md} $\S$Cancel
& 0.4732 \\

2
& \texttt{policy.md} $\S$Modify
& 0.4722
& \texttt{tools.py} docstring
& 0.4722 \\

3
& Architecture $\rightarrow$ routing
& 0.4910
& \texttt{policy.md} $\S$Cancel
& 0.4830 \\

4
& Routed \texttt{\_modify.md}
& 0.5122
& \texttt{tools.py} docstring
& 0.4847 \\

5
& Routed modification refinement
& 0.5420
& Global \texttt{AGENT\_INSTRUCTION}
& 0.5123 \\

\bottomrule
\end{tabular}
\end{table}

\subsection{Analysis of Generalization to Held-Out Tasks}
\label{appdx:heldout-analysis}

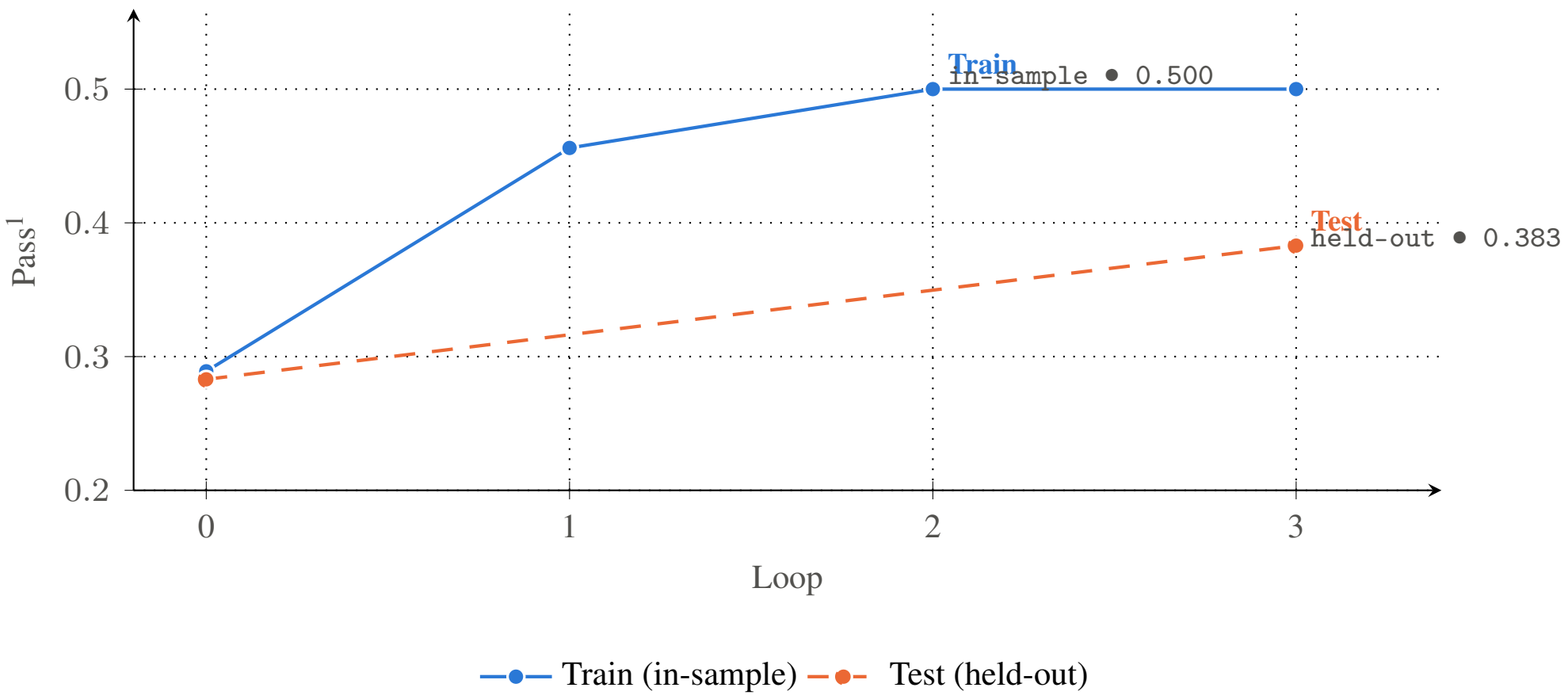
\begin{figure}[htbp]
\begin{center}
\begin{tikzpicture}
\begin{axis}[
    width=12.5cm,
    height=5.6cm,
    xmin=-0.2,
    xmax=3.4,
    ymin=0.20,
    ymax=0.56,
    xtick={0,1,2,3},
    xticklabels={0,1,2,3},
    ytick={0.20,0.30,0.40,0.50},
    axis lines=left,
    axis line style={draw=rule},
    tick style={draw=rule},
    grid=major,
    grid style={dotted, draw=rule},
    ylabel={Pass\textsuperscript{1}},
    xlabel={Loop},
    label style={font=\footnotesize\color{inksoft}},
    tick label style={font=\footnotesize\color{inksoft}},
    legend style={
        font=\footnotesize,
        draw=none,
        fill=none,
        at={(0.5,-0.32)},
        anchor=north,
        legend columns=2
    },
    legend cell align={left},
    clip=false,
]

\addplot[
    series1,
    thick,
    mark=*,
    mark options={
        fill=series1,
        draw=white,
        line width=0.6pt
    }
]
coordinates {
    (0,0.289)
    (1,0.456)
    (2,0.500)
    (3,0.500)
};
\addlegendentry{Train (in-sample)}

\addplot[
    series2,
    thick,
    dashed,
    dash pattern=on 5pt off 4pt,
    mark=*,
    mark options={
        fill=series2,
        draw=white,
        line width=0.6pt
    }
]
coordinates {
    (0,0.283)
    (3,0.383)
};
\addlegendentry{Test (held-out)}

\node[
    series1,
    font=\scriptsize\bfseries,
    anchor=south west
] at (axis cs:2,0.500) {Train};

\node[
    inksoft,
    font=\scriptsize\ttfamily,
    anchor=south west
] at (axis cs:2,0.488) {in-sample \textbullet{} 0.500};

\node[
    series2,
    font=\scriptsize\bfseries,
    anchor=south west
] at (axis cs:3,0.383) {Test};

\node[
    inksoft,
    font=\scriptsize\ttfamily,
    anchor=south west
] at (axis cs:3,0.371) {held-out \textbullet{} 0.383};

\end{axis}
\end{tikzpicture}
\end{center}

\caption{
Train-to-test generalization of SWO on $\tau^2$-bench Airline.
The agent is optimized on $30$ training tasks and evaluated on $20$
held-out tasks that are never exposed during optimization.
SWO improves training Pass$^1$ from $0.289$ to $0.500$ and held-out
Pass$^1$ from $0.283$ to $0.383$.
}
\label{fig:train-test-generalization}
\end{figure}

We additionally evaluate whether the workflow modifications discovered by SWO
generalize beyond the tasks used during optimization. We optimize the agent
using only $30$ training tasks and evaluate the resulting workflow on $20$
held-out tasks that are never exposed to the optimizer. As shown in
Figure~\ref{fig:train-test-generalization}, training Pass$^1$ improves from
$0.289$ to $0.500$, while held-out Pass$^1$ improves from $0.283$ to
$0.383$ $(+0.100)$.

The improvement is not limited to individual training failures. The resulting
workflow exhibits a more general behavior: when a request violates the policy,
the agent maintains the constraint even under repeated user pressure. On the
held-out set, REFUSE/VERIFY performance improves from $0.667$ to $0.833$,
while BOOKING performance increases from $0.25$ to $0.75$ despite the limited
number of training examples.

However, not all modifications generalize well. A rule designed to handle
modification-related failures becomes overly restrictive and reduces held-out
MODIFY performance from $0.571$ to $0.429$. A similar regression is observed
during full-data optimization, where the rule is eventually reverted. These
results suggest that SWO can discover transferable workflow improvements while
also illustrating that some localized repairs may introduce regressions on
unseen tasks.

\end{document}